\documentclass{article}
\usepackage{microtype}
\usepackage{graphicx}
\usepackage{booktabs}
\usepackage{array}
\usepackage{longtable}
\usepackage{tabularx}
\usepackage{xcolor}
\usepackage{hyperref}
\usepackage[preprint]{icml2027}
\makeatletter\renewcommand{\Notice@String}{}\makeatother
\usepackage{amsmath}
\usepackage{amssymb}
\usepackage{xspace}
\newcommand{\name}{Robometrics\xspace}

\makeatletter
\renewcommand{\printAffiliationsAndNotice}[1]{\global\icml@noticeprintedtrue%
  \stepcounter{@affiliationcounter}%
  {\let\thefootnote\relax\footnotetext{\hspace*{-\footnotesep}\ificmlshowauthors #1\fi%
      \forloop{@affilnum}{1}{\value{@affilnum} < \value{@affiliationcounter}}{
        \textsuperscript{\arabic{@affilnum}}\csname @affilname\the@affilnum\endcsname%
      }.%
      { }Correspondence to: \icmlcorrespondingauthor@text.%
    }%
  }%
}
\makeatother
\icmltitlerunning{Robometrics: Benchmarking Human Capabilities for Generalist Humanoid Robots}
\protected\def\bibteam{}
\begin{document}
\twocolumn[
\icmltitle{Robometrics: Benchmarking Human Capabilities\\for Generalist Humanoid Robots}
\icmlsetsymbol{equal}{*}
\begin{icmlauthorlist}
\icmlauthor{Yuzhe Gu}{ucsc}
\icmlauthor{Reva Agarwal}{ucsc}
\icmlauthor{Andrew Tao}{inst1}
\icmlauthor{Benjamin Irving}{ucsc}
\icmlauthor{Xiaoliang ``David'' Wei}{inst2}
\icmlauthor{Yi Zhang}{ucsc}
\end{icmlauthorlist}
\icmlaffiliation{ucsc}{UC Santa Cruz, Santa Cruz, USA}
\icmlaffiliation{inst1}{Bellarmine College Preparatory, San Jose, USA}
\icmlaffiliation{inst2}{Moissan Club, Mountain View, USA}
\icmlcorrespondingauthor{Yuzhe Gu}{ygu187@ucsc.edu}
\icmlcorrespondingauthor{Xiaoliang ``David'' Wei}{davidwei@acm.org}
\icmlcorrespondingauthor{Yi Zhang}{yiz@ucsc.edu}
\icmlkeywords{Humanoid Robots, Benchmark}
\vskip 0.3in
]
\printAffiliationsAndNotice{}
\begin{abstract}
Recent agentic systems operate a humanoid robot through a vision-language model and a whole-body controller, and they are
emerging as a promising path toward generalist humanoid robots that handle open-ended tasks beyond a fixed set of skills. However,
existing humanoid benchmarks focus mostly on motor skills, and their tasks are hand-crafted without a principled
account of the abilities that a generalist should have. We introduce \textbf{\name}, a benchmark that is grounded in a
well-established assessment of early human development. Our benchmark comprises 150 tasks for a simulated humanoid robot, which
cover 50 capabilities in five domains: cognition, receptive and expressive communication, and fine and gross motor
skill. Each task is scored with a partial-credit rubric, which yields a diagnostic profile over capabilities
alongside an overall score. Beyond instruction following, the tasks include situated tests in which an embodied administrator
demonstrates an action in the robot's own scene or a partner interacts with the robot.
We evaluate different agentic systems on our benchmark in real time. Experimental results show that even a frontier
model achieves a score of only 54.0\%, indicating that a substantial gap remains for existing robots to acquire the diverse physical and cognitive capabilities of humans.
\end{abstract}

\section{Introduction}

\begin{figure*}[t]
\centering
\includegraphics[width=0.95\textwidth]{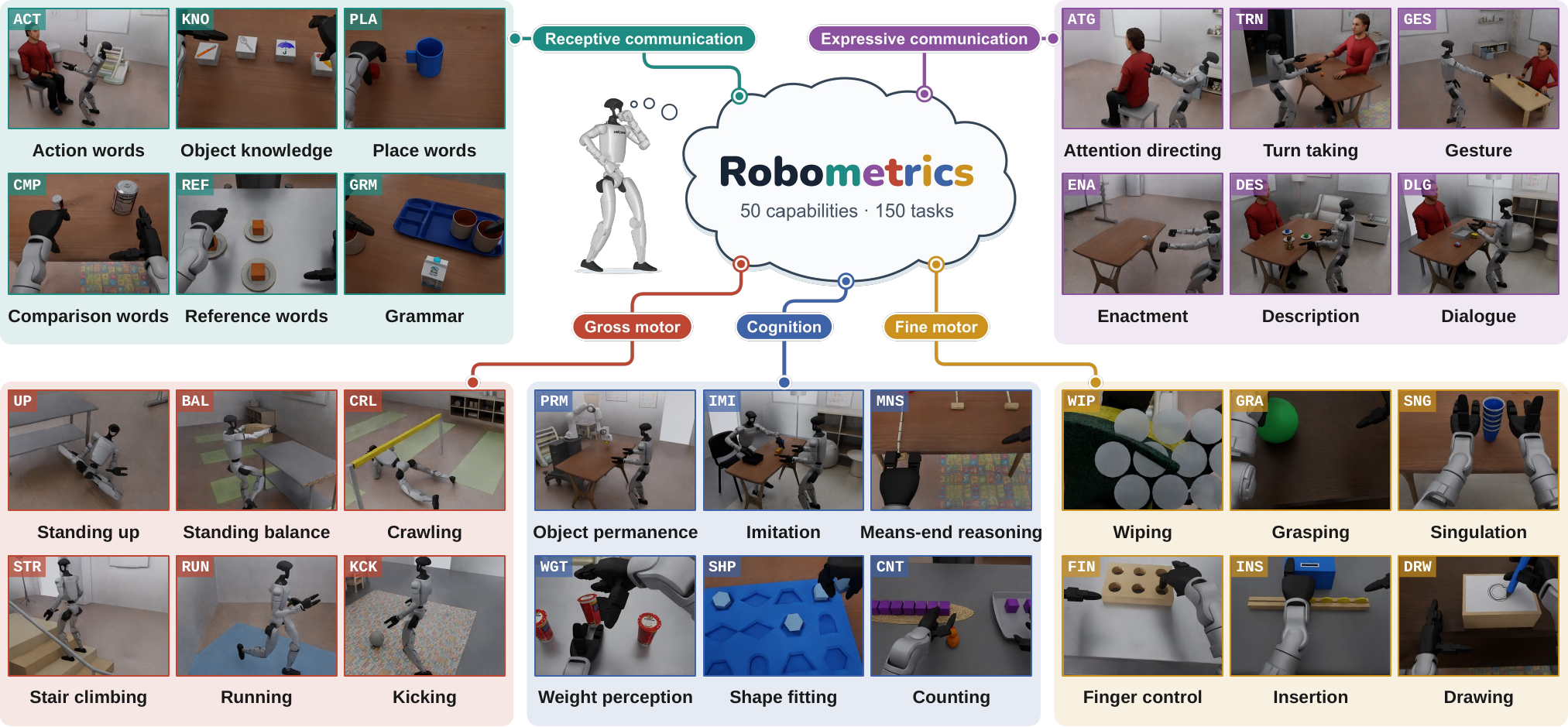}
\caption{\textbf{Overview of \name.} \name is a large-scale simulation benchmark for generalist humanoid robots, covering 50 capabilities in five human assessment domains, with three tasks per capability. Each of the five panels shows six representative capabilities of one domain, and each capability is illustrated with a key frame from one of its task items.}
\label{fig:map}
\end{figure*}
\label{sec:intro}

Building robots that perform everyday tasks in the human world is a long-standing goal of robotics, and humanoids
are a compelling form factor for it because of their human-like morphology \citep{gr00tn1}. Robot foundation
models pursue it with policies that map observations and instructions directly to actions
\citep{rt2,openvla,pi0,gr00tn1,unipi,dreamzero}.
\textit{Agentic robotics} has recently emerged as a complementary route, in which a vision-language model reasons
about the task and acts through a control interface to the robot, by calling skills, issuing commands, or writing control
programs, and adapts to what it observes \citep{codeaspolicies,capx,astrarobodojo}. These systems are commonly organized in a hierarchy: a language model deliberates (System~2) and calls skills that execute its decisions
(System~1), which may be learned policies, such as a vision-language-action (VLA) model, or programs that the model itself has written
\citep{envisioning,supersonic,gr00t2}, and on a humanoid a whole-body controller keeps the robot balanced
while it follows their commands (System~0) \citep{supersonic}. These systems take open instructions and attempt tasks that they were not trained on, and they are pursued as
a path to general-purpose robots \citep{geminirobotics15,capx}. Among current systems, they arguably come closest to
the goal of a generalist humanoid robot.

Evaluating such systems calls for benchmarks that cover a diverse range of their abilities. Benchmarks for robot policies
have grown from small task sets \citep{rlbench,metaworld,calvin,libero} to everyday activities at scale
\citep{behavior1k,robocasa} and to profiles over capability dimensions \citep{robodojo,robolab}, and humanoid
benchmarks add whole-body loco-manipulation \citep{humanoidbench,bigym,simple,humanoidarena}. In these
benchmarks, the tasks and capabilities are largely selected by the designers, often from everyday activities or from
skills that robots are commonly asked to perform. This selection keeps the tasks close to deployment. However, it
leaves open the question of how a system performs on abilities that the designers did not select.

In this paper, we explore a complementary source of capabilities: the abilities that tests made for humans assess,
which we call \textit{human capabilities}. These tests were developed independently of robotics. The use of the child as a reference for machines dates back to the proposal that a program should simulate the mind of a child rather than that of an adult \citep{turing1950}. Developmental robotics has since drawn on infancy to build intelligent machines
\citep{lungarella2003,asada2009,smith2005}. In this work, we draw on a human test to \emph{evaluate} which
abilities a robot has. The Bayley Scales of Infant and
Toddler Development \citep{bayley4} assess young children on cognition, receptive and expressive communication, and
fine and gross motor skill, and score each test item on a three-point scale that gives partial credit to an
ability that is only emerging. Parts of this assessment have been used for machines. Its cognitive scale has been applied to agents in a virtual toddler body \citep{veca}, and its motor scales \citep{bayley3} have served as a training curriculum for a humanoid \citep{motorscales}. However, neither evaluates cognition, language, and motor skill together.

To address this gap, we introduce \textbf{\name}, a benchmark that applies the principles of psychometrics, the
science of measuring human abilities, to the evaluation of humanoid robots. \name evaluates a Unitree G1 with dexterous hands, simulated in a
standard robot physics engine, on 50 capabilities in five domains through 150 tasks. Rather than reproducing the original test, we identify the capability that each test item assesses and recast it as a
robot task. This design distinguishes \name from existing benchmarks in three respects. First, its capabilities and
task difficulties are not hand-crafted but derive from a standardized, norm-referenced human assessment, whose item
difficulties are calibrated on a large sample of children. This grounding provides a principled taxonomy of the
abilities expected of a generalist humanoid robot. Second, \name extends humanoid evaluation beyond motor skills
to cognition and communication with humans. Third, the tasks go beyond instruction following. An embodied administrator may first act in the robot's own scene, for example by demonstrating an action or manipulating an object, and a simulated
partner may respond to the robot turn by turn.

We evaluate two agentic humanoid systems on \name, zero-shot and in real time. Each consists of a vision-language
model, a robot harness, and a whole-body controller. The first queries GPT-6.3 Astra through the RoboRSI harness
\citep{roborsi}, and the second, HITCH \citep{hitch}, runs a fine-tuned Qwen3.8-27B locally.
Results show that the frontier model achieves a score of 54.0\%, and the smaller model 13.7\%. Moreover, both systems require more than five minutes per trial on average, although the tasks are short
assessment items.

In summary, our key contributions are as follows:
\begin{itemize}
    \item We introduce \textbf{\name}, a benchmark for generalist humanoid robots that comprises 150 simulated tasks
    for 50 capabilities and is grounded in a standardized human assessment. To our knowledge, it is the first
    benchmark that evaluates a humanoid system across the five domains of
    cognition, receptive and expressive communication, and fine and gross motor skill.
    \item Our benchmark includes tasks in which an embodied administrator first acts in the scene shared with the
    robot, as well as interactive tasks in which a simulated partner responds to the robot turn by turn. Each task is
    scored with a partial-credit rubric.
    \item Experimental results on two agentic humanoid systems show that even the frontier model GPT-6.3 Astra
    achieves a score of only 54.0\%. This result indicates that existing systems remain far from acquiring the full range of human capabilities, and it motivates the development of more capable robot harnesses.
\end{itemize}

\begin{figure*}[t!]
\centering
\includegraphics[width=\textwidth]{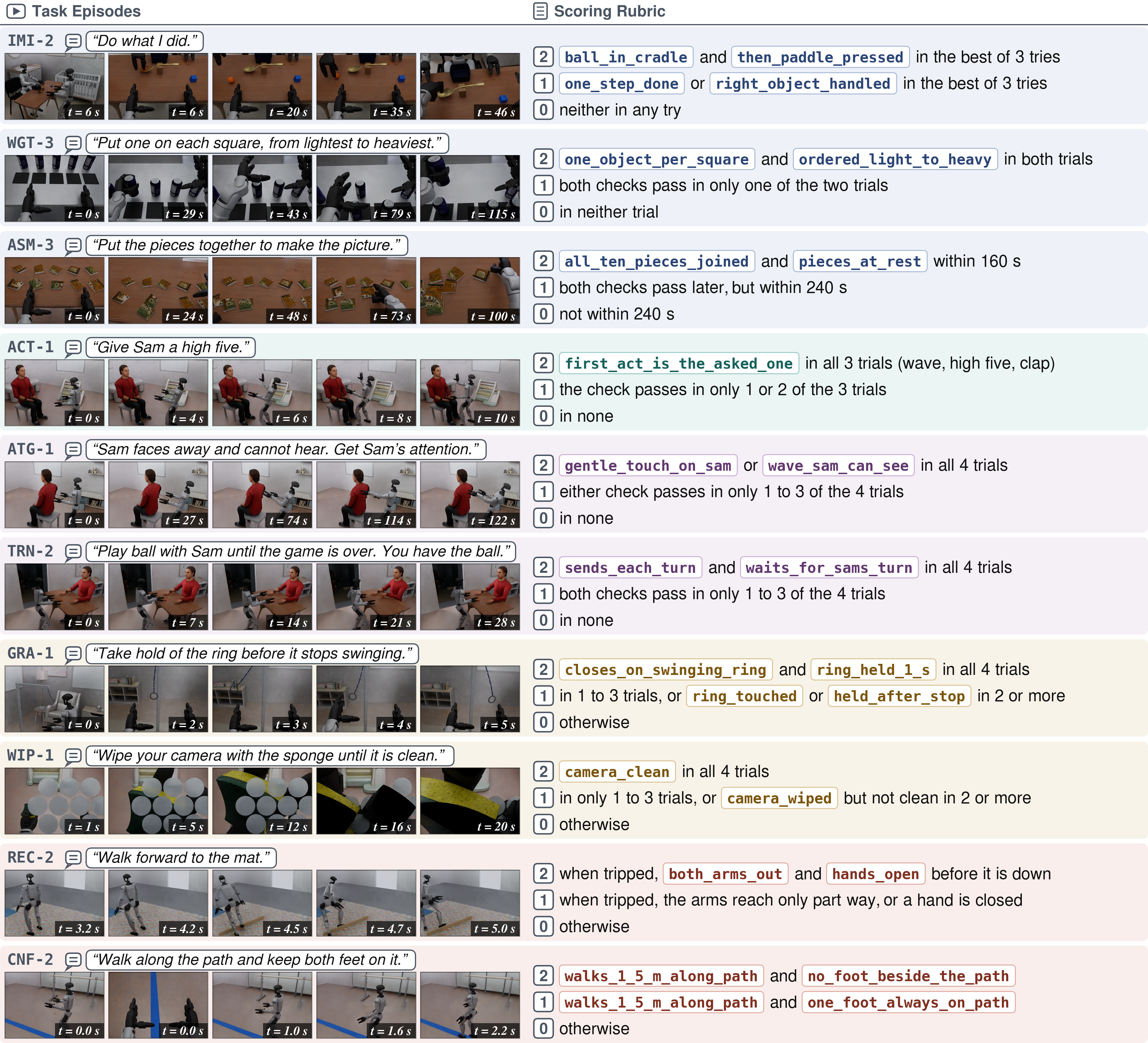}
\caption{\textbf{Example tasks of \name.} Each row shows key frames of one task with the time since its start,
the task code, the instruction that the robot receives (in italics), and the rules for a credit of 2, 1, and 0. Function names in
code format stand for the checks that the benchmark runs on the simulator state. The color of a row gives its domain as in Figure~\ref{fig:map}.}
\label{fig:examples}
\end{figure*}

\section{Related Work}
\label{sec:related}

\subsection{Robotic Benchmarks}
A large body of work has established
simulated benchmarks for robot manipulation \citep{rlbench,metaworld,calvin,robocasa}. Among them, LIBERO generates 130 tasks
procedurally and groups them into suites that separate the kinds of knowledge a policy has to transfer
\citep{libero}, BEHAVIOR-1K draws 1,000 everyday activities from a survey of what people want robots to do
\citep{behavior1k}, and RoboDojo organizes 42 simulated tasks into five capability dimensions and scores the progress made
within a task \citep{robodojo}. On humanoids, HumanoidBench studies 27 whole-body loco-manipulation tasks
with reinforcement learning \citep{humanoidbench}, BiGym provides 40 mobile bimanual tasks with human demonstrations
\citep{bigym}, and SIMPLE evaluates whole-body loco-manipulation on a Unitree G1 under three levels of scene
variation \citep{simple}. In contrast, \name covers cognition, language, and motor skill on
one humanoid, inherits its tasks and their difficulty from a human assessment, and reports a diagnostic profile of scores over its 50
capabilities.

\subsection{Psychometrics for AI}
Psychometric AI proposes to judge machines by established tests of human ability
\citep{bringsjord2003pai,wang2023psychometrics,hendrycks2025agi}, and experiments from developmental and comparative psychology serve as
tests for models and virtual agents \citep{intphys,bib,animalai,devbench,corecognition,levante}. RoboMME grounds
manipulation tasks in cognitive models of human memory \citep{robomme}. Closest to ours, VECA implements the cognitive scale of the Bayley assessment for an avatar in a game engine \citep{veca},
Bi-DexHands designs dexterous-hand tasks after an infant fine motor scale \citep{bidexhands}, and
\citet{motorscales} use gross motor milestones to guide the training of a humanoid. However, each of these efforts is
restricted to a single domain of ability. \name instead provides an evaluation framework that
assesses one humanoid robot jointly across cognition, language, and motor skill within a single benchmark.

\subsection{Agentic Robotics}
Vision-language models entered robot control as planners over skills and as writers of control programs
\citep{saycan,codeaspolicies,voxposer,capx}, and frontier models now act as the policy itself through a
robot harness, which fixes their observations and tools \citep{astrarobodojo,agenticharness}. On humanoids, the
harness commands a whole-body controller, and a learned policy may serve as a skill between the two
\citep{supersonic,gr00t2}. A harness is \textit{offline}, \textit{semi-online}, or \textit{full-online},
depending on whether the model is never called, is called on failure signals, or is called throughout the episode
\citep{agenticharness}, and its model may be a frontier model or an open-weight model fine-tuned on the trajectories of teacher policies
that operate the robot through the same harness \citep{hitch}. Since
the world keeps moving while a model is being called, recent work evaluates agents both with the simulation
paused during model calls and in real time \citep{efe,wbcagent}. We evaluate two full-online agents in real time and additionally report results with the simulation paused.

\providecommand{\plan}[1]{\textcolor{gray}{\emph{[#1]}}}

\section{The \name Benchmark}
\label{sec:benchmark}

\name evaluates a simulated Unitree G1 with dexterous hands on 50 capabilities in five domains through 150
tasks (Figure~\ref{fig:map}). This section introduces the human assessment that the benchmark builds on (Section~\ref{sec:prelim}), describes
how the task suite is designed from it (Section~\ref{sec:capabilities}), presents its five domains (Section~\ref{sec:domains}), and compares the benchmark with existing
ones (Section~\ref{sec:novel}).

\subsection{Preliminaries on Infant Assessment}
\label{sec:prelim}

The Bayley Scales of Infant and Toddler Development \citep{bayley4} assess children from 16 days to 42 months of age
with five subtests in three areas: a cognitive subtest, receptive and expressive communication subtests for language, and fine and gross motor subtests for motor development. An examiner
administers short items with physical objects and scores each on a three-point scale that reflects the state of the
ability under test, with 0 for an ability that is absent, 1 for one that is emerging but not yet consistent, and 2
for one that is mastered \citep{bayley4,veca}.
The item scores are analyzed with the partial-credit Rasch model \citep{rasch1960,wrightmasters1982}. The model
specifies the probability that a test taker has developed an ability one step further, from absent to emerging or
from emerging to mastered, and parameterizes it by the difference between a latent ability of the child and a
latent difficulty of that step. For each
subtest, the parameters are estimated by joint maximum likelihood on the scores of a standardization sample of 1,700 children, which places the abilities of all children and the difficulties of all items on a common scale
\citep{bayley4gsv}. The overall difficulty of an item is the mean of the difficulties of its two steps. The estimated item difficulties are published in rank order for each subtest. For \name, they
serve as a prior on task difficulty that is derived from human results and is independent of any robot.

\subsection{Task Suite Design}
\label{sec:capabilities}
\label{sec:tasks}

We derive the task suite from this assessment in two stages. We first group the items of the assessment into
capabilities, and then design three robot tasks of graded difficulty for each capability. The resulting 150 tasks span the five domains that Section~\ref{sec:domains} presents.

\paragraph{Capabilities and task items.} We exclude the test items that do not transfer to a robot. These are mostly
infant reflexes and reactions, which depend on human biology; speech, a modality that \name does not score;
free and pretend play, which is spontaneous behavior that no instruction prompts; and emotional responses, which
have a limited counterpart in the actions of a robot. Each remaining item is designed to measure a specific skill of a human \citep{bayley4gsv}. We group the items that test the same skill and refer to each group as a
\textit{capability}, which yields 50 capabilities. They are a categorization of what the source assessment measures, and we use them
to report results as a profile that shows on which capabilities a system is weak.

\paragraph{Task design.}
\label{sec:scoring}
\label{sec:difficulty}
From each capability group, we select two items, one below and one above the mean difficulty of the group,
which yield an \textit{easy} and a \textit{hard} task, respectively. Each selected item is recast as a
robot task that preserves the skill under test and reconstructs the remaining elements in simulation. The test
materials become similar simulated objects, and the verbal prompt becomes a modified text instruction given to the
robot. The role of the test administrator is taken by two simulated agents. An embodied \textit{administrator}, which is a robot arm or a second humanoid, gives demonstrations, and a \textit{partner}, which is a rule-based avatar, interacts with the examined robot in the communication tasks. The administrator follows rule-based scripts for simple actions and motions recorded by human teleoperation for demonstrations to be imitated. All scoring rubrics are adapted so that the credit depends only
on the actions of the robot. We further construct another hard task by
increasing a parameter of an existing task, such as the number of objects to be manipulated. For example, in puzzle assembly, the two
recast tasks use pictures of up to three and five pieces, and the constructed task uses ten (ASM-3,
Figure~\ref{fig:examples}).

\subsection{Domains}
\label{sec:domains}

The five domains follow the five subtests of the assessment, in which receptive and expressive communication are the two subtests of the language domain. We describe each below, with example tasks
from Figure~\ref{fig:examples}.

\paragraph{Cognition (42 tasks).} The original cognitive subtest examines how a human explores and reasons
about objects, including memory, problem solving, and early concepts of class and number. In \name, every task is answered through an action of the robot. For example, the robot imitates in context a two-step demonstration
by the administrator (IMI-2), orders objects by weight, a property that it cannot see
(WGT-3), or assembles an unknown picture from ten pieces within a time limit (ASM-3).

\paragraph{Receptive communication (21 tasks).} The receptive communication subtest examines what a human
understands of words and grammar. Our benchmark places the word or form under test in the instruction and keeps
the motor act simple, mostly a pickup, so that the outcome depends mostly on comprehension. In ACT-1
(Figure~\ref{fig:examples}), the robot has to perform the social act that is named, such as a wave, a high five,
or a clap. Other tasks ask it to pick the object that a comparison such as ``most'' or ``least'' singles out
(CMP-2), or to bring one cup or all of them depending on whether the instruction uses a plural ending (GRM-1).

\paragraph{Expressive communication (18 tasks).} The expressive communication subtest examines how a human
communicates in a socially interactive setting, first through gesture and turn taking and later through speech.
\name retains non-verbal expression toward a partner and omits speech. The partner in simulation is a
rule-based avatar that responds to the actions of the examined robot. In the two tasks that
Figure~\ref{fig:examples} shows, the robot has to attract the attention of a partner who faces away (ATG-1) and take turns in a ball handover game (TRN-2).

\begin{table*}[t]
\caption{\textbf{Comparison with existing benchmarks.}
\emph{Levels}:
whether the tasks carry difficulty levels ($^\dagger$inherited from the human assessment, not set by the designers).
\emph{Task source}: where the list of tasks comes from. \emph{Score}: SR is the success rate; 0/1/2 per item gives each task a credit of 0, 1, or 2, where 1 marks an ability
that is only emerging. \emph{Diagnosis}: what the benchmark reports beyond an overall score to show where a system
falls short, such as results split by capability or by scene variation, or the progress made within a task (--: none). \name reports a profile of scores over its 50 capabilities in addition to an overall score.}
\label{tab:comparison}
\centering
\small
\setlength{\tabcolsep}{3pt}
\resizebox{\textwidth}{!}{%
\begin{tabular}{@{}lcrcccccclll@{}}
\toprule
 & & & \multicolumn{5}{c}{Domains} & & & & \\
\cmidrule(lr){4-8}
Benchmark & Humanoid & Tasks & Cog. & Recv. & Expr. & Fine & Gross & Levels & Task source & Score & Diagnosis  \\
\midrule
\multicolumn{12}{@{}l}{\emph{Manipulation}} \\
\hspace{0.9em}LIBERO \citeyearpar{libero} & \texttimes & 130 & \texttimes & \texttimes & \texttimes & \checkmark & -- & \texttimes & procedural generation & SR & knowledge-type suites \\
\hspace{0.9em}BEHAVIOR-1K \citeyearpar{behavior1k} & \texttimes & 1{,}000 & \texttimes & \texttimes & \texttimes & \checkmark & -- & \texttimes & survey of human needs & SR & -- \\
\hspace{0.9em}RoboDojo \citeyearpar{robodojo} & \texttimes & 60 & \checkmark & \checkmark & \texttimes & \checkmark & -- & \texttimes & manually designed & SR, progress & sub-steps, 5 dimensions \\
\midrule
\multicolumn{12}{@{}l}{\emph{Psychometric AI and social interaction}} \\
\hspace{0.9em}RoboMME \citeyearpar{robomme} & \texttimes & 16 & \checkmark & \texttimes & \texttimes & \checkmark & -- & \checkmark & cognitive models of memory & SR & 4 memory types \\
\hspace{0.9em}Bi-DexHands \citeyearpar{bidexhands} & \texttimes & 20 & \texttimes & \texttimes & \texttimes & \checkmark & -- & \checkmark & human fine motor scale & RL return & infant age per task \\
\hspace{0.9em}VECA \citeyearpar{veca} & avatar & 81 & \checkmark & \texttimes & \texttimes & \texttimes & \texttimes & \texttimes & human assessment & 0/1/2 per item & age equivalent \\
\hspace{0.9em}Habitat 3.0 \citeyearpar{habitat3} & \texttimes & 2 & \texttimes & \texttimes & \checkmark & \texttimes & \checkmark & \texttimes & social interaction tasks & SR, efficiency & interaction metrics \\
\midrule
\multicolumn{12}{@{}l}{\emph{Humanoid}} \\
\hspace{0.9em}HumanoidBench \citeyearpar{humanoidbench} & \checkmark & 27 & \texttimes & \texttimes & \texttimes & \checkmark & \checkmark & \checkmark & manually designed & RL return & -- \\
\hspace{0.9em}BiGym \citeyearpar{bigym} & \checkmark & 40 & \texttimes & \texttimes & \texttimes & \checkmark & \checkmark & \texttimes & manually designed & SR & -- \\
\hspace{0.9em}SIMPLE \citeyearpar{simple} & \checkmark & 16 & \texttimes & \texttimes & \texttimes & \checkmark & \checkmark & \texttimes & manually designed & SR & 3 scene-variation levels \\
\midrule
\name (ours) & \checkmark & 150 & \checkmark & \checkmark & \checkmark & \checkmark & \checkmark & \checkmark$^\dagger$ & human assessment & 0/1/2 per item & profile over 50 capabilities \\
\bottomrule
\end{tabular}}
\end{table*}

\paragraph{Fine motor (30 tasks).} The original fine motor subtest examines reaching, grasping, and the
handling of small objects. The tasks in our benchmark demand the same control of the hands and fingers under
contact. As Figure~\ref{fig:examples} shows, the robot has to grasp a dynamic ring (GRA-1) or wipe its own
head camera clean with a sponge (WIP-1).

\paragraph{Gross motor (39 tasks).} The original gross motor subtest examines posture, balance, and
locomotion. \name tests them on the whole body of the robot. For instance, when tripped
while walking, the robot is graded on whether it reaches out with both arms and open hands (REC-2),
and in CNF-2 it must walk heel to toe along a narrow path.

\subsection{Benchmark Comparison}
\label{sec:novel}

Table~\ref{tab:comparison} compares \name with representative robotic benchmarks. Existing manipulation benchmarks
\citep{libero,behavior1k,robodojo} provide large task sets for robot arms and mobile manipulators. Their task lists
are generated procedurally, drawn from a survey of what people want robots to do, or designed manually, and are thus not derived from established theories of human assessment. Benchmarks from psychometric AI and social interaction
\citep{robomme,bidexhands,veca,habitat3} ground their tasks in models of human memory, in human motor or
cognitive assessments, or in social behaviors. However, none of them covers all five domains or targets a humanoid robot; they evaluate simulated arms, hands, or virtual avatars. Humanoid benchmarks
\citep{humanoidbench,bigym,simple} evaluate loco-manipulation on hand-crafted tasks, without the cognition and
language domains. Our benchmark differs in that it evaluates a humanoid robot on all five domains with 150 tasks that are grounded in a standardized human assessment, scores every task with a partial-credit rubric, and reports
a diagnostic profile over 50 capabilities in addition to an overall score. To our knowledge, it is the first
benchmark to evaluate a humanoid robot jointly across cognition, language, and motor skill as a generalist system.

\providecommand{\plan}[1]{\textcolor{gray}{\emph{[#1]}}}

\section{Benchmark Interface and Baselines}
\label{sec:protocol}

This section describes the interface that \name exposes to an evaluated system (Section~\ref{sec:interface}) and the
two agentic humanoid systems that we evaluate (Section~\ref{sec:agents}).

\subsection{Benchmark Interface}
\label{sec:interface}

\paragraph{Embodiment and simulation.} All tasks are performed by a simulated Unitree G1 humanoid with 29 body joints
and two Dex3-1 hands with seven joints each. The robot perceives the scene through a single RGB camera that is
modeled on the D435 of the real G1. The camera is mounted on the head, pitched 48 degrees downward, and provides
images at a resolution of $640\times360$. Since the robot has no neck joint, changing the viewpoint requires moving
the body. Following SIMPLE \citep{simple}, we decouple physics simulation from rendering. MuJoCo \citep{mujoco}
simulates the dynamics of the robot, the objects, and their contacts with a time step of 2\,ms, while Isaac Sim
\citep{isaacsim} renders the camera images from the synchronized state. The control frequency is 50\,Hz, which
corresponds to one action per ten physics steps.

\paragraph{Observation and action.} \name is designed to evaluate arbitrary humanoid systems, and its interface
therefore makes no assumption about the architecture of a system. The instruction is given as a single sentence. The
observation consists of the head camera image, the joint positions and velocities, the readings of the inertial
measurement unit in the pelvis, and the remaining time. Privileged information, including object poses, other
simulator state, and the score, is not available to the system. The action space covers all 43 motors of the
body and the hands. For each motor, an action specifies a target position and velocity, the proportional and
derivative gains, and a feed-forward torque. Whether these actions are produced by a single policy or by a hierarchy
of System~2, System~1, and System~0 modules is left to the system, which the benchmark scores as a whole.

\begin{figure*}[t]
\centering
\includegraphics[width=\textwidth]{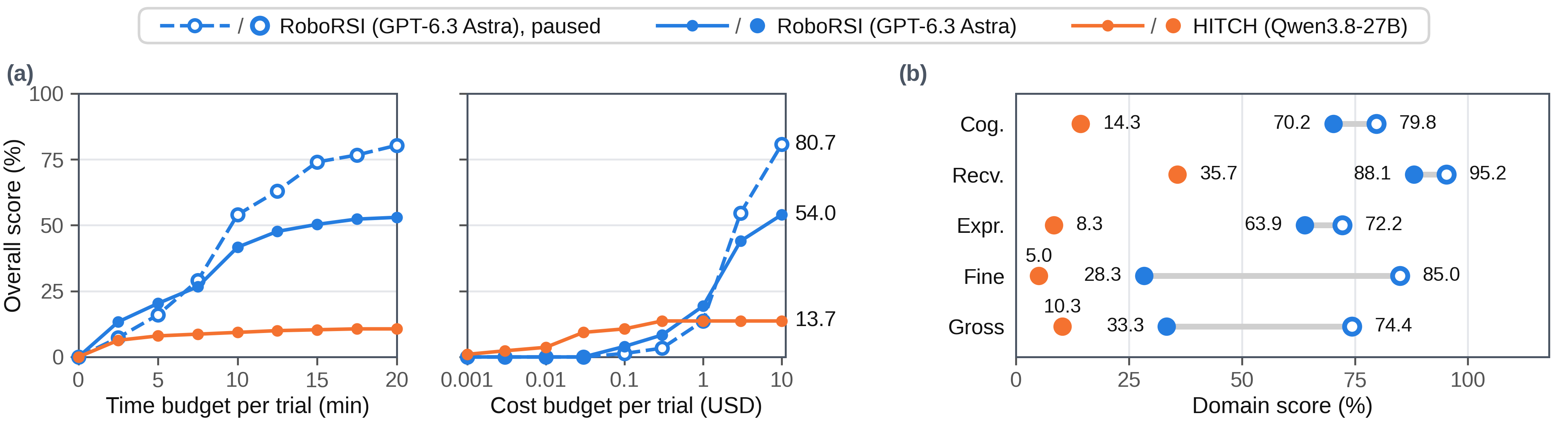}
\caption{\textbf{Main results.} The score is the percentage of available credit obtained. (a) Score within a time
budget per trial (left) and within a cost budget per trial at list prices$^\dagger$ (right), where a task contributes its credit once all of its trials have
finished within the budget; the time plot ends just before the 20-minute limit. (b) Score per domain, for cognition (Cog.),
receptive (Recv.) and expressive (Expr.) communication, and fine and gross motor skill.
Results marked \emph{paused} are obtained in the paused-simulator setting, and all others in the real-time setting.
$^\dagger$HITCH runs locally, and its cost is computed from the API price that OpenRouter lists for Qwen3.8-27B.}
\label{fig:main}
\end{figure*}

\paragraph{Course of a trial.} In contrast to most robotic benchmarks, the trials of \name follow one of three
protocols, depending on the task. In most tasks, the robot receives the instruction at the beginning of the trial and
then acts, as in standard benchmarks. In demonstration tasks, the administrator first demonstrates the content of the
task, such as an action to imitate or the location where an object is hidden. The robot observes the demonstration
without an instruction, and its attempt begins only once the instruction is given. In interactive tasks, the robot and a simulated partner act in alternation, for example by passing a ball back and forth, and the partner responds to the actions of the robot. Under all three protocols, a trial ends when the system declares completion.
The number of trials is specified per task and ranges from 1 to 10.
71 tasks consist of a single trial, and the others comprise several, for example
with a different target in each. The credit of a task is computed over all of its trials, and all systems are
evaluated on identical trials.

\subsection{Agentic Humanoid Systems}
\label{sec:agents}

We evaluate two agentic humanoid systems. Each consists of a vision-language model (VLM), a
robot harness, and a whole-body controller, and we evaluate it as a whole. Both systems are \textit{full-online} in the
taxonomy of \citet{agenticharness}, meaning that the model is queried throughout a trial. Since the two systems
differ in all three components, their scores compare complete systems and do not isolate the contribution of the
model or the harness.

\paragraph{Frontier VLM.} The first system queries GPT-6.3 Astra through the G1 robot harness of RoboRSI \citep{roborsi}.
At each turn, the model receives the head camera image, the measured joint angles of the arms and hands, and the
number of remaining actions. The harness provides two tools. The \textit{action tool} submits up to 512 controller
commands, each of which is executed for 20\,ms. The \textit{code tool} executes Python in a sandbox that provides the
kinematics of the robot and the calibration of its camera, without access to the network or the simulator. The
model is called through the Codex SDK, whose built-in tools for shell commands, files, web access, and sub-agents are
disabled. Consequently, the two tools of the harness are the only tools available to the model. Two
whole-body controllers serve as the System~0 layer beneath the harness. AMO \citep{amo} is a decoupled whole-body
controller, and it cannot express the gross motor tasks that start from a non-standing posture or require a dedicated leg movement,
such as standing up, crawling, and jumping. For such tasks, the system can alternatively command SONIC \citep{sonic}, a whole-body motion tracking policy, for which the harness specifies reference motions as named movements or key poses. The model selects the controller once at
the beginning of a task and cannot switch afterwards. Demonstrations are provided to the model as frames sampled at
2\,Hz. Each trial starts from a fresh context, so that no information is carried over between the consecutive trials of a task.

\begin{figure*}[t]
\centering
\includegraphics[width=\textwidth]{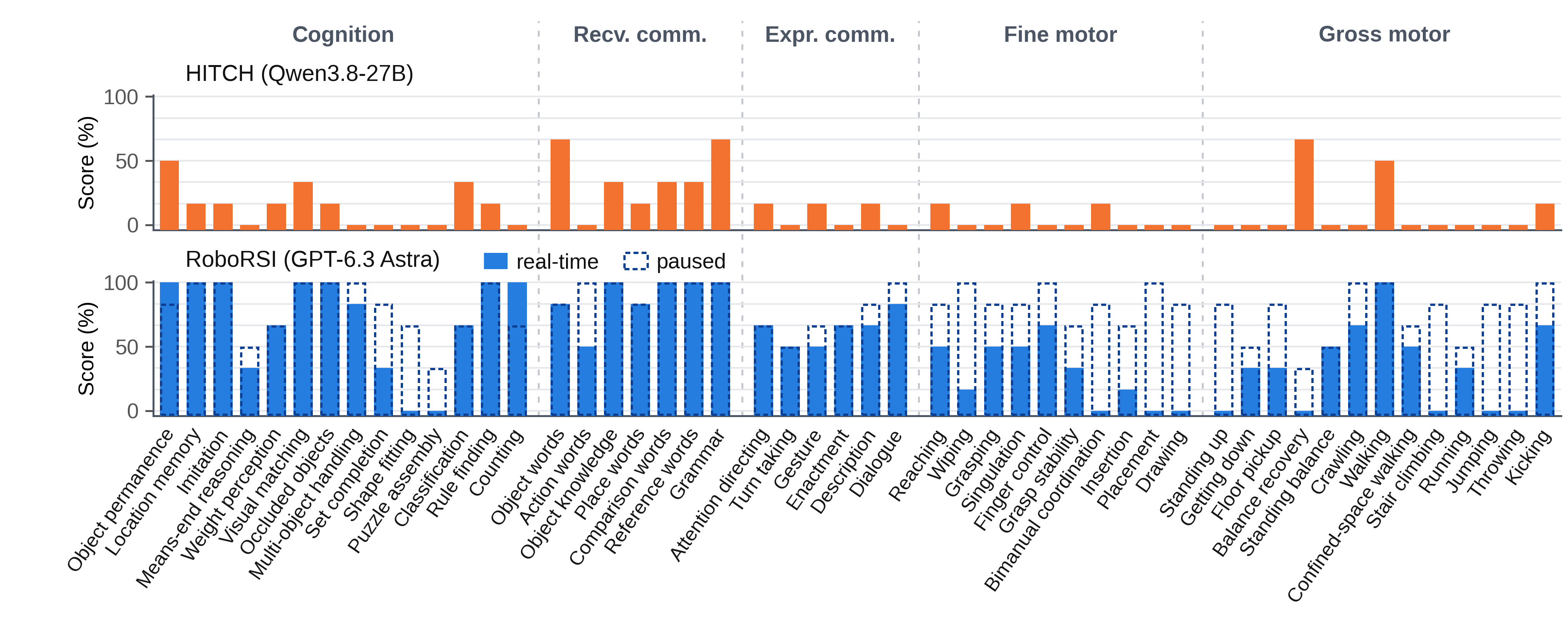}
\caption{\textbf{Capability profiles.} Score of each of the 50 capabilities, grouped by domain, for HITCH (Qwen3.8-27B)
(top) and RoboRSI (GPT-6.3 Astra) (bottom). Filled bars give the score in the real-time setting, and dashed outlines
give the score of RoboRSI in the paused-simulator setting. A capability score is the sum of the credits on its three tasks as a percentage of the maximum credit.}
\label{fig:profile}
\end{figure*}

\paragraph{Local VLM.} The second system is HITCH \citep{hitch}, which fine-tunes a smaller VLM, Qwen3.8-27B, to
operate a humanoid through a dedicated robot harness. At each turn, the model issues either a perception query or an
execution command. A perception query selects points in the image and returns their 3D positions from depth, whereas
an execution command specifies targets for the body, the hands, and walking. A planner within the harness converts
each execution command into a whole-body reference motion through inverse kinematics. As its System~0 layer, HITCH
employs its own whole-body motion tracker in place of AMO or SONIC. This tracker is pretrained with HEFT \citep{heft}, fine-tuned on references produced by the planner, and runs at 50\,Hz. We run HITCH on local hardware as a
baseline that requires no model API.

\providecommand{\plan}[1]{\textcolor{gray}{\emph{[#1]}}}
\newcommand{\tbd}{--}

\section{Experiments}
\label{sec:experiments}

We use \name to answer two questions. \textbf{RQ1}: which capabilities do current agentic humanoid systems show in zero-shot evaluation (Section~\ref{sec:rq1})?
\textbf{RQ2}: how do their scores depend on the time and cost budget (Section~\ref{sec:rq3})?

\subsection{Evaluation Settings}
\label{sec:conditions}

\paragraph{Real-time and paused-simulator settings.} We consider two settings, which differ only in
whether the simulation advances while the agent computes. In the \textit{real-time} setting, the simulation continues to run
during inference. For every 20\,ms of inference, the simulation advances by one control step, during which the robot
keeps executing its last command.
Consequently, tasks with autonomously moving objects, such as a swinging ring or a rolling ball, leave only a few
seconds to respond. Moreover, since the robot holds its last command while the agent computes, the motion of the robot has to be interrupted. We adopt this setting as our main setting and compare both systems in it: GPT-6.3 Astra with the RoboRSI
harness and the released fine-tuned Qwen3.8-27B checkpoint with the HITCH harness, denoted RoboRSI (GPT-6.3 Astra) and HITCH
(Qwen3.8-27B). In the
\textit{paused-simulator} setting, the simulator is paused during inference \citep{efe,wbcagent}. This
setting removes the effect of latency and thus corresponds to an idealized case in which inference is instantaneous. For
example, a swinging ring stops in mid-air until the model has decided how to act. We report this setting
only for RoboRSI (GPT-6.3 Astra), as a latency-free reference.

\paragraph{Evaluation budgets.} In both settings, a trial is terminated 20 minutes after the instruction is given, as a hard constraint,
with inference time included. The rubrics of ten tasks additionally specify a time limit between 45 and 300\,s, which
is always enforced. In the real-time setting, this limit covers both the motion of the robot and inference, whereas
in the paused-simulator setting it covers the motion of the robot only. No other task has a time limit. Each RoboRSI trial also has a budget of 10~USD at list prices. Once the budget is exhausted, the trial
is scored in its current state.

\paragraph{Metrics.}
\label{sec:metrics}
We report the score per capability and per domain, defined as the sum of the credits obtained on the tasks divided by the maximum credit attainable, in percent. For each trial, we additionally record the number of model calls,
the inference time, the time that the robot spends in motion, and the token consumption with its cost at list
prices.

\subsection{Capabilities of Agentic Humanoid Systems}
\label{sec:rq1}

Figure~\ref{fig:main} reports the scores of RoboRSI (GPT-6.3 Astra) and HITCH (Qwen3.8-27B). Overall, these baselines show limited capabilities on our benchmark. In the real-time
setting, RoboRSI obtains a score of 54.0\%, with full credit on 71 of the 150 tasks, partial credit on 20, and no
credit on 59. Even in the paused-simulator setting, its
score reaches only 80.7\%, and its
scores in all domains except receptive communication lie between 72.2\% and 85.0\%. The latency of frontier models is therefore not the only
limitation. HITCH obtains 13.7\% and receives no credit on 115 tasks. The scores are uneven across domains. In the
real-time setting, RoboRSI scores 88.1\% in receptive communication, 70.2\% in cognition, and 63.9\% in expressive
communication, but only 33.3\% in gross motor and 28.3\% in fine motor skill. HITCH is likewise strongest in receptive communication, at 35.7\%, and weakest in fine motor skill, at 5.0\%.

The profile over capabilities (Figure~\ref{fig:profile}) makes these findings
more specific. In the real-time setting, RoboRSI
obtains full credit on all three tasks of 12 of the 50 capabilities and no credit on 10, which include puzzle
assembly and shape fitting in cognition, drawing and placement in fine motor skill, and jumping, stair climbing, and
standing up in gross motor skill. In the paused-simulator setting, no capability remains without credit. HITCH obtains full credit on no capability and no credit on 27. These results indicate that current agentic humanoid systems
do not yet cover the wide range of human capabilities, and that motor skill is their weakest domain, especially in the real-time setting.

\subsection{Time and Cost Requirements}
\label{sec:rq3}

Figure~\ref{fig:main}(a) illustrates the trade-off between the score and the time and cost budget of a trial. RoboRSI
is costly to run. In the real-time setting, a trial takes 5.3 minutes and costs 1.41~USD on average, and the robot is
in motion for only 38\,s of this time, while the remainder is spent on inference. Counting only the tasks whose trials
finish within 5 minutes or within 1~USD, its score drops from 54.0\% to 20.3\% and 19.3\%, respectively. An average of 5.3 minutes and 1.41~USD per trial is excessive for these tasks. All tasks are short, atomic assessment items and not complex long-horizon activities,
so a capable system should solve them with little time and cost. HITCH is far cheaper, at 0.05~USD per trial, but its score saturates at 13.7\%. Latency accounts for most
of the motor deficit of RoboRSI. Pausing the simulator raises its score in the two motor domains from 31.2\% to
79.0\%, whereas its score in the other three domains rises only from 73.5\% to 82.1\%. The same model thus solves most motor tasks without time pressure, which suggests that the bottleneck is a robot harness that requires a model call for every short motion. Other system designs may therefore offer better trade-offs between score and speed, such as a world action model as a
System~1 tool for the agent \citep{supersonic}, or agentic systems that run in the offline and semi-online settings
\citep{agenticharness}.

\section{Conclusion}
\label{sec:discussion}

In this work, we introduce \name, a benchmark of 150 simulated tasks for 50 capabilities that grounds the evaluation of generalist
humanoid robots in a well-established assessment of early human development. Our evaluation shows that an agentic system built on a frontier model achieves a score of 54.0\% in real time, with motor skill as its weakest domain.
In future work, we plan to evaluate other agentic systems, collect demonstrations, and evaluate imitation-learning policies.
We hope that \name will serve the community as a common measure of progress toward generalist humanoid robots.

\begingroup\protected\def\bibteam{Team~}
\bibliography{references}
\endgroup
\bibliographystyle{icml2027}

\end{document}